# The Idealization Spiral: How Moving the Goalposts for AI “Intelligence” Inflates Our Picture of the Human Mind

Mario De Caro
Università Roma Tre
Tufts University

Giuseppe Sartori
University of Padova
Scuola Alti Studi IMT Lucca

The so-called “Tesler’s Theorem”[1] (the barbed witticism that “intelligence is whatever hasn’t been done yet by a machine”) states the well-known shifting criterion of intelligence recognition: as soon as an artificial system does something that used to be seen as a sign of mental ability, it is then described as ordinary, automated, computational. In this paper, we propose a similar barbed “Corollary” to Tesler’s Theorem: as the criteria are raised for machines, human mental processing is idealized by many, as a system that is more integrated, general, consistent and autonomous than the evidence shows it to be. Using psychological and neurological data, we argue that using this idealized model of human mental processing to judge the true abilities of artificial systems distorts the comparison. We ask which model of human mental processing is implicit in this comparison – single-factor or multi-factorial – is implicit in this comparison and propose that a short-term memory effect may account for the bias. We end with a proposal for a multi-factorial model of intelligence.

## 1. Case studies of benchmark shifts

A recurring pattern run through many familiar cases: we treat some ability as a proxy for intelligence, and once a machine performs it well, we demote it, reinterpreting it as something other than a real test of intelligence. This phenomenon is sometimes called the “AI effect” (McCorduck, 2004); here we refer to it as the “Tesler effect”.

Of course, it is not always illegitimate to change how we see a test as a proxy for intelligence. Tests may be saturated, they may have methodological flaws, or they may turn out to not actually measure what they initially seemed to. What we are interested in is a more specific phenomenon: machine performance can lead to a rethinking of the very thing the test was seen as measuring. That this can be hard to distinguish in principle is worth stressing. A helpful rule of thumb is to consider whether the change in interpretation is based on evidence concerning the test (saturation, exploitability, poor construct validity) or merely on the fact that it has been passed by a machine. The cases we review range from cases of legitimate test revision to those more clearly exemplifying retroactive reappraisal. They illustrate the Tesler effect and provide the background for the Corollary developed in the next section.

### *i. ImageNet*

ImageNet (Russakovsky et al., 2015) is perhaps the most well-known environment for direct comparison of human and machine object recognition. The same year, He et al. (2015) showed a model that improved on the reported human-level error rate for the test. Later work complicated the picture. Recht et al. (2019) found an 11-14 percent decrease in performance on a new ImageNet test set, while Hendrycks et al. (2019) found significant performance decreases for more complex, natural images. These are solid reasons to be cautious about the claim of “superhuman” visual recognition. Just because a model scores highly on a specific test does not mean it can reliably recognize objects. ImageNet is a good example of the central distinction we are drawing. Modifying the interpretation of the test based on evidence of its limits is not by itself a case of the Tesler effect. The Tesler effect occurs only when a justification along these methodological lines is exaggerated into the much stronger claim that the ability tested by the test is no longer taken to be a sign of intelligence once a machine has learned it.

### *ii. GLUE*

A similar story played out in natural language understanding. GLUE (Wang et al., 2018) was proposed as a general natural language understanding test. When transformer models were able to exceed certain human baselines reported, the test authors proposed the more complex SuperGLUE, stating that the original test had “limited headroom” (Wang et al., 2019). The move to harder tests was a methodologically reasonable response. When human baselines were better measured, humans still performed better than the models on certain tasks (Nangia & Bowman, 2019). However, as these tests became passable by models, more controversy over whether good task performance was a sign of linguistic understanding emerged. Bender and Koller (2020) argued that data-trained learners have “no way to learn meaning”. GLUE raises but does not settle the question of where reasonable methodological refinement ends and where the retroactive reinterpretation of the ability measured begins.

### *iii. The Winograd Schema Challenge*

Regarding commonsense reasoning, Levesque et al. (2012) introduced the Winograd Schema Challenge as “an alternative to the Turing Test” for measuring commonsense reasoning. For a while, the Winograd Schema Challenge was thought of as the gold standard for true understanding. After systems started doing well on this challenge, Kocijan et al. (2023) published a paper titled “The Defeat of the Winograd Schema Challenge,” asserting that the challenge was no longer a convincing demonstration of understanding because models could use pattern matching to answer the questions and didn’t have to produce an explanation. Levesque (2014, 27) himself explicitly worried about “cheap tricks” and advocated for more comprehensive evaluation methods. This case is a great example of the difficulties in distinguishing between truly identifying a flaw in a benchmark and changing the definition of what success at that benchmark can be used to infer after the fact.

### *iv. Board games*

Board games have long been seen as a kind of informal measure of intelligence. Back in 1958, Allen Newell, J. C. Shaw, and Herbert Simon wrote that chess was “the intellectual game *par excellence* … the core of human intellectual endeavor”; later, Go was described as a “grand challenge” for AI (Gelly et al., 2012). But after Deep Blue, AlphaGo, and AlphaZero proved that machines could master these games, this was refashioned as brute force, or at least not enough to count as evidence of intelligence. As Douglas Hofstadter once jokingly said, “My God, I used to think chess required thought. Now I realize it doesn’t” (quoted in Weber, 1996). The fact that you can describe a result mechanistically does not make it less impressive, though (Kieval, 2024). What’s more, Chase and Simon (1973) provided evidence that human expertise in chess relies heavily on recognizing the familiar patterns of pieces on the board: stronger players’ advantage in recalling meaningful chess positions vanished when the pieces were arranged randomly. More recently, Salant et al. (2025) demonstrated a similar effect in Chess960, in which the initial position of the pieces is randomized within some constraints. This points to an explanation of expertise in terms of chess pattern knowledge as opposed to a more general superior memory. So, chess masters aren’t immune from “mechanisms” either. Of course, this doesn’t show that the human and the machine are doing the same thing, but it does point to why just finding a mechanism isn’t enough to deny that some performance is intelligent. Clearly, this is another Tesler-like transformation of an ability once considered the intellectual activity *par excellence* to a weaker form of evidence for intelligence after machines demonstrate that ability.

### *v. The Turing Test*

The first of these benchmarks is of course the Turing Test, or “Imitation game”, which is an operational reworking of the question of machine intelligence into one of conversational competence along human lines. The rise of large language models (LLMs) has led people to increasingly assert that the Turing Test is “broken” (Oremus 2022). However, Jones and Bergen (2024, 2025) contend that the test still has something to say about human-like communication and deception, even if it is insufficient as evidence of understanding. There has been a transformation of the test from an operational measure of machine intelligence to a measure of the capacity to mimic human conversational behavior. Another example of how success at a benchmark can be used to redefine its import after the fact.

### *vi. Mathematics*

This domain is especially relevant to the issue at hand, for it has a long history of being viewed as a test of machine intelligence when the task is to find proofs rather than perform calculations. It has been associated with creativity and intuition (Simon and Newell 1958, pp. 7-8), described as still out of reach for AI (Hendrycks et al. 2021) and “a notable milestone in human-level automated reasoning” (Trinh et al. 2024) in the case of theorem proving at the Olympiad level. While none of the formulations involved in these statements rendered mathematics a sufficient condition for artificial general intelligence, they did give weight to mathematical achievement as evidence.

However, the developments of 2025-2026 began to test these assumptions. In July 2025, an advanced iteration of Gemini Deep Think managed to solve five out of six problems of the International Mathematical Olympiad in the form of natural-language solutions, earning an officially graded score of 35/42, equivalent to a gold medal (Luong & Lockhart, 2025). Davis and Marcus (2025), while explicitly acknowledging that the results were impressive, nevertheless wondered whether success in competitions would generalize to original mathematical research or other forms of problem solving.

Soon afterwards, in May 2026, an OpenAI model managed to disprove Erdős’s planar unit-distance conjecture, followed by a human-verified, simplified, and generalized version of the proof prepared by an external team of mathematicians (Alon et al., 2026). This was a novel result bridging discrete geometry and advanced methods from algebraic number theory. And in August,

OpenAI (2026) released an additional ten results in mathematics and theoretical computer science accompanied by papers and Lean proof certificates.

Finally, Ai-assisted proofs of two Millennium Prize Problems were announced in the second half of 2026: the Navier-Stokes existence and smoothness problem and the Riemann hypothesis which concerns the distribution of prime numbers. The latter, in particular, has inspired both awe and worry. On November 20, 2026, Levent Alpöge from Anthropic revealed that he had managed to produce a proof, developed with Claude (which, according to Alpöge, made crucial contributions that largely exceeded his own expertise) and formalized in roughly 17 million lines of Lean code. Since then, the formalization has passed several independent checks and shortened versions of it have been made available as well, but it is not yet fully understood by a human expert. Marcus (2026) stressed that the proof was to a large extent human-directed and required a specialized mathematical infrastructure. Moreover, he wondered whether such capabilities would generalize to other domains of science. But what one should note here is that these qualms constitute a new benchmark of artificial intelligence. After all, it was previously the case that the capabilities in question carried some weight in terms of evidence; yet, when they become the province of artificial systems and get recognized as such, the criteria change. Once more, we can see Tesler’s “theorem” in action.

## 2. A Corollary of Tesler’s Theorem: idealizing the human standard

As we have observed, the (pseudo-)Theorem known as “Tesler’s Theorem” describes a phenomenon whereby machine accomplishments tend to be downgraded: when machines have been able to accomplish X, X is no longer a valid measure of intelligence. The (pseudo-)Corollary has to do with the flip side of the coin: the human side. The Corollary modifies the Theorem’s statement that “intelligence is whatever machines have not been able to accomplish yet” by adding the corollary phrase “and humans accomplish it well,” and moves in the opposite direction from the Theorem: as the machine standard is lowered, the human standard is raised. “True” intelligence then is defined by what are in fact capacities possessed in partial and patchy form by human beings in reality: capacities such as broad generalization, coherent models of the world, trustworthy self-monitoring, originality, or autonomy.

This, then, is the asymmetry of a comparison that is not between the reality of machine limitations and the reality of human cognition, but rather between the reality of machine limitations and the idealized notion of the human mind. This phenomenon can be called the “idealization spiral,” because the Tesler phenomenon – whereby machine accomplishment is downgraded – at the same time is one factor in the paradoxical situation whereby the scope of artificial intelligence is defined more narrowly and the notion of intelligence as compared to machines is inflated. The question, which of course all psychologists know, is what yardstick: are machines being compared to average neurotypical subjects, or to a hypothetical 99th percentile subject who never makes a mistake?

Of course, not every call for a more stringent standard is questionable. As we noted above, ImageNet and GLUE indicate that it may indeed be scientifically legitimate to revise a standard, but the problem arises when the standard is revised not in order to establish a genuine lack of validity, but rather simply to exclude a capacity from “true intelligence” retroactively, or to impose on machines requirements that do not apply to average human cognition. Seth (2026) has warned of one type of bias, warning that if we are too quick to equate the human mind with machines, we may overestimate the latter and underestimate the former. We must pay attention, though, to the flip side as well: idealizing human cognition may lead to underestimating machines, by comparing them to an idealized notion of capacities that humans in fact only have in partial and patchy form. Santoro and Monin (2023) provide empirical evidence for a related phenomenon of a shifting standard: they found that exposure to AI developments may cause people to consider supposedly characteristically human traits to be even more important, in a sense reviving the very illusion of uniqueness that we humans have always cherished.

The Corollary touches on several other suggestions already in the literature. Buckner (2013) introduced the term “anthropofabulation” for the tendency in comparative psychology to assess animal cognition by comparison to an inflated notion of the average human, a diagnosis he has subsequently expanded to evaluating deep neural networks (Buckner, 2023). Firestone (2020) has distinguished between performance and competence and argued for “species-fair” comparisons of humans and machines, and Millière and Rathkopf (2024) identify anthropocentric biases in evaluating LLMs, such as the idea that any failure of performance is evidence of the absence of a competence. The Corollary’s added insight is the insight that the shifting standard for measuring AI intelligence often occurs in tandem with the idealization of human capacities: often, the Tesler effect and the idealization of human cognition reinforce each other. For example, Chomsky, Roberts, and Watumull (2023) contrast human explanatory thought and machine pattern matching, accentuating human capacities without really paying attention to the associative, habitual, and fragmentary aspects of much human cognition (Lee 2023).

From the Corollary, a methodological implication follows, which we call the “principle of comparative symmetry”. Claims regarding the divergence between artificial and human cognition should compare actual artificial systems with the empirically measured reality of human cognition, spelling out the limitations of each. This in practice means comparing with actual human baselines: actual human scores on the same tasks under the same conditions, reported with variance, rather than assumed a priori to be at ceiling. This of course is standard practice in psychology and neuropsychology, in which no score is interpreted without knowing the normative data for neurotypical subjects, in which it is known that performance varies with age and education, and so on. In the following subsections, we will apply this principle to some standard claims: that LLMs are “merely next-word predictors,” that they rely too much on training set frequencies, that they hallucinate or confabulate, that they are not reliable as a source of facts, that they are subject to distraction by irrelevant content, that they are bad at dealing with negation, and that they are overconfident. Some of these limitations have been significantly reduced as models have improved (see section c): for example, the rate of hallucinated citations has dropped from 55% for GPT-3.5 to about 1% or less in most recent models (Walters & Wilder, 2023; Queen & Zou, 2026). They are real limitations, but have we measured the human side of the comparison with the same rigor? To be clear, showing that humans have similar limitations does not establish that human and machine cognition are equivalent or rely on the same mechanisms. It does, however, undermine the use of those limitations alone as evidence of a categorical divide between them.

One might object that the asymmetry is justified: in the human case, the subject is already known to be intelligent on other grounds, and the test is simply a measure of rank, while in the machine case the same test score is supposed to show the presence of intelligence itself, perhaps by means of a route not available to humans, such as having been exposed to the test stimuli during training. This objection has merit: it highlights why tests normed on humans cannot be transferred uncritically to machines and why robustness and construct validity must be established. This objection goes only so far, though: it concerns the relative strength of the evidence, not the standard. It warrants closer scrutiny of what a machine’s success demonstrates, but not justify the evaluation of that success against an idealized conception of the human mind unsupported by psychological evidence.

This comparative framework also implies that it makes more sense to think of intelligence as a multidimensional profile rather than as a binary threshold. Various capacities – such as generalization, prediction, factual reliability, self-monitoring, planning, and autonomy – can vary, in human and machine alike, to some extent independently and in varying degree. This is familiar to neuropsychologists: for example, some patients exhibit severe memory impairments despite preserved reasoning abilities, while others show the reverse pattern. The symmetrical comparison, then, should not simply be a matter of whether a system “has intelligence” or not, but what cognitive and agential capacities it exhibits, to what extent, and under what conditions. We will apply this symmetrical comparison in the following subsections to the criticisms that most frequently are leveled against language models, beginning with next-word prediction.

### *a. “LLMs are just next-word predictors”*

The common criticism that LLMs are “just next-word predictors” claims that their linguistic output is based merely on probabilistic predictions of the most likely continuations, as learned from the patterns in the training set.[3] Autoregressive LLMs do indeed generate text one token at a time based on a conditional probability distribution over the possible next tokens. However, this merely points to the computational mechanism, without itself saying what cognitive capacities may or may not result from it. Moreover, the importance of prediction is not a categorical difference between machines and humans: in fact, over forty years of psycholinguistics suggest the opposite.

As a matter of fact, psycholinguistics has studied extensively how humans process language as it is delivered in real time, the topic usually investigated under the label of “online sentence processing.” Among the important research lines are those investigating event-related potentials (ERPs), particularly the N400 (Kutas & Hillyard, 1980; Kutas & Federmeier, 2011). The N400 is a negative-going component of the ERP, peaking around 400 ms after stimulus onset, which varies in amplitude according to semantic fit and to the context of the stimulus. For example, in the sentence “I take my coffee with cream and …” an unpredictable continuation results in a larger N400 than a highly expected one such as “sugar.” The response is graded: the amplitude varies systematically with the contextual expectancy and semantic relatedness (Kutas & Hillyard, 1984), so it is not simply that the N400 is “on” for anomalous words and “off” for expected ones. The same logic applies to the frequency of the incoming word: holding context constant, low-frequency words result in larger N400 responses than high-frequency words. But the frequency effect diminishes as the sentence context makes the word more predictable, and in fact disappears under strong semantic constraints (Van Petten & Kutas, 1990, 1991; Kutas & Federmeier, 2011): in practice, frequency provides a context-independent prior that is increasingly outweighted by context-dependent expectations. These results show that humans are sensitive to prediction in their linguistic processing and that they generate predictions regarding what is to come linguistically in real time. Intracranial recordings (Goldstein et al., 2022) provide more direct evidence that the human brain is actively predicting the words that it is about to hear while listening to natural language, a computational principle that it shares with autoregressive language models. Schrimpf et al. (2021) also found that models that best predicted the next word were those that best predicted the brain’s response to language. Oh and Linzen (2026), though, note that improvements in model accuracy have been accompanied by a poorer fit to human reading data (see the further discussion below in section f).

Models of language allow us to make the connection quantitative: the surprisal of a word, defined as the negative logarithm of its conditional probability, predicts the amplitude of the N400 in naturalistic sentences (Frank et al., 2015). Among various predictor variables, GPT-3 surprisal was the best predictor of single-trial N400 amplitude, suggesting that the seemingly diverse N400 effects of expectancy, plausibility, and semantic similarity can all be reduced to a matter of the degree to which words are predictable (Michaelov et al., 2024). Even for unpredictable words, the relationship is graded, combining linear and logarithmic functions of the probability as estimated by GPT-2 (Szewczyk & Federmeier, 2022), and it has been formalized in models of the N400 as the updating of a probabilistic meaning representation (Rabovsky et al., 2018). Although the correspondence is functional, and the N400 is not a general measure of prediction error (Michaelov & Bergen, 2020), it is striking that the variable that the language model computes is the best predictor, among those compared, of the brain response that psycholinguists have been studying for decades.

This is not to say that humans and LLMs are computationally equivalent in processing sentences. The point is more modest and methodological: if prediction is an integral part of human language processing as well, the fact that LLMs use prediction heavily does not in itself constitute a difference in kind between machine and human intelligence. What we must then ask is what sort of representations, generalizations, and context-dependent operations the two systems use and how they differ.

### *b. “LLM performance depends on frequency in the training data”*

The second objection, following on the heels of the discussion of the prediction mechanism, has to do with the training data. Multiple studies have shown that LLMs are sensitive to the frequency and distribution of the patterns in their training sets (McCoy et al., 2024; Wu et al., 2024), which may affect their outputs, and that they tend to reproduce patterns and scenarios that were frequent in the training data. Frequency sensitivity is a real limitation of LLMs and should be taken into consideration in assessing their generalization, but it should not be simply taken as a failure to generalize to all out-of-distribution cases: frequency sensitivity and out-of-distribution generalization are related but separate issues. Furthermore, and above all, frequency sensitivity is not something that machines have all to themselves: the frequency effect is one of the most robust effects in cognitive psychology.

Frequency effects are well established in human language processing, with differential exposure to linguistic forms playing a role in language acquisition, comprehension, and production (Ellis, 2002): they have been observed in phonology, syntax, morphology, and lexis, in both first- and second-language learning. Here are a few examples: phonological and phonotactic learning is affected by the frequency of sounds and sound sequences (Parra et al., 2011); high-frequency words tend to be read and spelled faster and more accurately than low-frequency words (Larionova & Martynova, 2022); repetition of grammatical structures facilitates comprehension and production (Supasiraprapa, 2019); high-frequency words and structures tend to be acquired earlier, in both first- and second-language acquisition (Ambridge et al., 2015). Frequency effects are thus as widespread in human language processing as they are in LLMs, which does not mean that they are the same in degree, mechanism, and generalization implications between the two; however, it does mean that we cannot simply use frequency dependence as the criterion that separates genuine cognitive human processing from mere statistical machine processing: a serious comparison must ask instead what the degree of frequency sensitivity is, under what conditions generalization beyond the familiar distributions occurs, and what other information modulates the sensitivity.

### *c. “LLMs hallucinate and make factual errors.*

The third objection moves from the learning mechanism to the outputs: in the literature on LLMs, “hallucination” is commonly used to refer to fluent production that is false, unfounded, or not grounded in the available evidence. These errors are a serious limitation, especially in contexts in which factual reliability matters. But we must be careful with the terms: hallucination is a term from the clinical and cognitive sciences that refers to a perceptual experience in the absence of the appropriate external stimulus, while confabulation refers to the production or endorsement of false information without any intent to deceive; neither term can simply be transferred to an artificial system. In the case of LLMs, “hallucination” and “confabulation” should therefore be treated as functional analogies, not as indications of shared psychological mechanisms. The related objection that LLMs are not reliable as a source of facts leads to the same comparative issue, and we consider both here together.

The comparative point is that generating content that is unfounded or distorted is not something alien to human cognition. Confabulation is particularly marked in certain neurological and psychiatric pathologies, but false, reconstructed, and confidently reported memories are also a feature of normal human cognition (Loftus & Palmer, 1974; Roediger & McDermott, 1995). Human remembering is a reconstructive process, not a matter of retrieving perfectly preserved records (Bartlett, 1932; Schacter, 1999): in ordinary circumstances, people can report details that were inferred, suggested, or fabricated during the reconstruction, and which were never part of their experience. Anybody who has had occasion to review eyewitness testimony in court knows how commonplace this is. And it is not just memory: normal individuals are also quick to produce confident but mistaken explanations of their own judgments and choices (Nisbett & Wilson, 1977; Johansson et al., 2005).

The same applies to simple factual errors. Hallucinations and factual errors are indeed real limitations of current LLMs, although for some of the best-performing models the rates of these errors have declined on several recent benchmarks.[4] But again, the appropriate comparison is not to an idealized notion of human memory as a repository of facts from which they can be retrieved without any distortion: cognitive psychology has extensively documented how human memory fails in many ways under many circumstances, including the effects of the retention interval, interference, source confusion, encoding conditions, and reconstructive inference.[5]

The decline is not limited to benchmark leaderboards. Queen and Zou (2026) revisited 50 of the most common findings about LLMs across 20 models released from July 2024 to September 2026: by their classification, 44% of the claims had expired in current models (defined as an effect whose magnitude had declined to one fifth or less of the original), 34% had weakened, 16% persisted, and 6% had strengthened. The predicted fraction of expired claims was 16% one year and 39% two years after publication, with an average time to expiry of 15.7 months. As a concrete example, Walters and Wilder (2023) found that 55% of the citations generated by GPT-3.5 were fabricated; Queen and Zou replicated this for GPT-3.5 Turbo (59%), and found around 1% for Claude Sonnet 5.5 and 0% for GPT-6.1 Sol, but for the same prompts, one of the models tested still fabricated 69%. But the decline is selective: those failures that have a verifiable answer (such as counting letters, performing arithmetic in different bases, or abandoning a correct response under pressure) have mostly expired; tendencies such as flattery, LLM judges’ self-preference, and a left political tendency have persisted or strengthened. In sum, the expired limitations expired, on average, in just a bit more than fifteen months.

Two caveats are in order. First, some limitations have not faded, but have merely weakened: in two-hop questions, Claude Sonnet 5.5 still makes an error about one time in ten even when it answers both sub-questions correctly (compare 43% in the original study with ChatGPT). Second, any claim about an LLM refers to a specific model at a specific time, and we should therefore follow the principle of comparative symmetry and specify the model and the time frame in which we are discussing LLM limitations (as we will for the case of ARC-AGI and CogGym below): any limitation that is demonstrated for a particular model cannot in itself constitute a categorical contrast with human cognition.

Returning to the human side of the comparison, experimental work on false memory shows that people can develop beliefs and, in some cases, memories of events or details that they have never experienced, as the result of such processes as imagination, misleading feedback, suggestion, and source confusion (Pezdek & Lam, 2007; Brewin & Andrews, 2017). It is not necessary to postulate that human false memories operate by the same mechanisms as LLM hallucinations: the point is simply that factual reliability is in ordinary human cognition itself a variable, fallible attribute. It varies from one individual to another, and it varies depending on cognitive circumstances (see Zhu et al., 2010, who found associations between susceptibility to misinformation-induced false memories and several cognitive abilities under specific experimental conditions). Human susceptibility to factual error is therefore not uniform. Therefore, we must ask what the human standard is.

The point of this, as we noted above, is that these kinds of errors can result from ordinary reconstructive processes, including the tendency to try to make coherent sense of incomplete data (Coltheart, 2017; Attali & Dalla Barba, 2013): the important point is that coherent but false outputs are not simply the result of pathological cognition. To contrast LLM errors with a notion of human memory as the faithful retrieval of data from its store is to idealize the human side of the comparison. As a related example, consider inferential false memories, in which people remember details or events that they did not actually experience but inferred from related information. Such distortions can arise from the flexible retrieval processes of episodic memory, including the recombination of separate episodes and misattribution of sources (Carpenter & Schacter, 2017). The relevance to the Corollary is that this shows that cognitive flexibility and cognitive error are not necessarily mutually exclusive: the very same processes that make it possible for humans to integrate, infer, and reconstruct information can also lead to distortions. In a sense, error is the price of flexibility.

This is not to say that hallucinations and factual errors in LLMs are not serious: the rates, causes, corrigibility, degree of confidence, and consequences may all differ substantially from those in humans. The point of the Corollary is more limited: we must not simply treat these kinds of errors as evidence of the lack of cognitive adequacy of an artificial system as compared to some implicit notion of human error-freeness; the comparison must be made against the empirically measured reality of human error (its rate, circumstances, mechanisms, and consequences), carefully distinguishing between similarities in outcome and differences in mechanism.

### *d. Further parallels and partial parallels*

Besides these three objections, seven further limitations or behaviors are often cited as signs that LLMs lack human-like cognition. For each of them the same question applies: has the human side of the contrast actually been measured? Table 1 summarizes these seven and the three limitations discussed above, and the paragraphs that follow briefly present the additional evidence.

**Table 1.** Limitations attributed to LLMs and their human counterparts

| Limitation attributed to LLMs | Evidence in LLMs | Human counterpart | Section |
| --- | --- | --- | --- |
| Next-word prediction | Text is generated by estimating next-token probabilities | N400 amplitude graded by contextual expectancy; neural prediction of upcoming words (Kutas & Hillyard, 1984; Goldstein et al., 2022) | a |
| Dependence on frequency | Behavior follows the frequency of patterns in training data (McCoy et al., 2024; Wu et al., 2024) | Frequency effects in phonology, reading, comprehension, and acquisition (Ellis, 2002; Ambridge et al., 2015) | b |
| Hallucination and factual errors | Fluent content that is false or unsupported | Reconstructive memory; false memories and confabulation in healthy people (Roediger & McDermott, 1995; Schacter, 1999; Coltheart, 2017) | c |
| Distraction by irrelevant information | Accuracy falls when irrelevant sentences are added to math problems (Shi et al., 2023) | Irrelevant information lowers accuracy on word problems; spotting it matters more than inhibiting it (Ng et al., 2017; Wang et al., 2016) | d |
| Difficulty with negation | Insensitivity to negation and errors on negated premises (Truong et al., 2023; Varshney et al., 2024; García-Ferrero et al., 2023) | Negative sentences processed in two steps and at a higher cost, reduced by supportive context (Tian & Breheny, 2016; Darley et al., 2020; Nordmeyer & Frank, 2023) | d |
| Overconfidence | Confidence exceeds accuracy; a pattern reminiscent of the Dunning–Kruger effect (Xiong et al., 2023; Singh et al., 2024) | Overestimation, overplacement, and overprecision (Moore & Healy, 2008; Moore & Schatz, 2017) | d |
| Sensitivity to wording | Accuracy varies with prompt wording and with the surface form of math | Question wording alters reports and framing alters choices (Loftus & Palmer, 1974; Tversky & | d |

| Limitation attributed to LLMs | Evidence in LLMs | Human counterpart | Section |
| --- | --- | --- | --- |
| | problems (Cao et al., 2024; Zhou et al., 2024); inconsistent relational wording is harder (Opedal et al., 2024) | Kahneman, 1981); inconsistent relational wording makes word problems harder (Lewis & Mayer, 1987) | |
| Content effects on reasoning | Accuracy depends on whether semantic content supports the logical answer (Lampinen et al., 2024) | The same effect in humans on inference, syllogisms, and the Wason task, with a different error pattern on the latter (Lampinen et al., 2024) | d |
| Effort on hard problems | Reasoning models generate more tokens for harder problems (de Varda et al., 2025) | Response times are longer for the same harder problems (de Varda et al., 2025) | d |
| Arithmetic errors (partial parallel) | Human-like consistency and transfer–comparison biases in comprehension and planning, but not in the execution step (Opedal et al., 2024) | The same biases in children (as reviewed in Opedal et al., 2024) | d |

*Irrelevant information*. Irrelevant context reduces grade-school arithmetic accuracy for LLMs (Shi et al., 2023) and for human solvers (Ng et al., 2017: students must detect rather than suppress irrelevant material; Wang et al., 2016: nonverbal reasoning skills correlate with success on these problems). This is only a qualitative comparison, however, since both human and model studies rely on different tasks and subject populations.

*Negation*. Moving from reasoning to language processing, LLMs often struggle to process or reason with negation (Truong et al., 2023), make more mistakes on negated statements (Varshney et al., 2024), and process negations less well than affirmations, often relying on spurious features (García-Ferrero et al., 2023). Negatives are also harder for humans to process than affirmatives: they appear to be processed in two stages (Tian & Breheny, 2016; Darley et al., 2020) but with a smaller cost in supportive contexts (Nordmeyer & Frank, 2023). This has long been a known result in psycholinguistics, but it is often treated in the literature as if there is no human analogue to LLMs’ struggles with negation.

*Overconfidence*. Similarly, LLMs are often more confident than their accuracy warrants (Xiong et al., 2023), and Singh et al. (2024) report a pattern reminiscent of the Dunning-Kruger effect (overconfidence in wrong answers). Of course, humans are also prone to overconfidence, and it takes three different forms (overestimation, overplacement, and overprecision: Moore & Healy, 2008; Moore & Schatz, 2017).

*Prompt and problem wording*. Both systems are also sensitive to wording. LLM accuracy depends on phrasing (Cao et al., 2024: up to 45 percentage points of win-rate difference between best and worst paraphrases for a given model) and on surface forms of math problems (Zhou et al., 2024); similarly for humans (e.g., Loftus & Palmer, 1974: verb in a question affects memory reports; Tversky & Kahneman, 1981: effect of frame on decisions; Lewis & Mayer, 1987: students struggle with word problems that use a relational phrasing inconsistent with the operation needed; LLMs reproduce this bias: Opedal et al., 2024). Lampinen et al. (2024) show that LLMs, like humans, are more accurate when semantic content aligns with a problem’s correct solution in natural language inference, syllogisms, and the Wason selection task, although in the latter case humans do much worse than large models and make a different pattern of errors.

*Reasoning as cost*. Another question is the cost of reasoning as opposed to accuracy. When reasoning models and humans work on the same problems, humans take longest to solve the same types of problems on which the models produce the most reasoning tokens, from cheap arithmetic to costly grid-like puzzles in the style of ARC (de Varda et al., 2025). This is some correspondence in cost, not in mechanism; the models’ reasoning traces are frequently flawed even when they get the correct answer.

*Arithmetic*. Correspondence between models and humans is only partial in arithmetic. Opedal et al. (2024) found that LLMs show human-like biases in interpreting and planning arithmetic word problems, but not in the final stage of executing arithmetic expressions. Therefore, arithmetic computation is one case in which the evidence suggests a difference which the principle of symmetry does not annul, and we should plainly state it.

These correspondences between models and humans, just like those in the preceding subsections (a-c), are correspondences of outcome, not of mechanism, and in many cases may vary in magnitude between models and humans. What we see, then, is that none of these limitations by themselves distinguishes human and artificial intelligence; but neither is it true that all model-human parallels hold, as arithmetic shows. We have not here mentioned long dialogue coherence loss: the best-documented case (Laban et al., 2025) refers to step-by-step instructions in multi-turn dialogs, with an average drop of about 39 percent, and not to fatigue, so there is no ground for comparison to human fatigue.

These subsections have counter-argued the critics on their own terms; but they have also been essentially a reactive line of argument. Implicitly, they take for granted a specific notion of human intelligence – implied by this sort of criticism – that machine intelligence is meant to approximate, without ever making this notion explicit or evaluating it against data. To take the argument to a higher level, then, in what follows we will switch from asking whether language models share particular human limitation to examining the human standard itself: should intelligence be understood as a one-dimensional construct, as the notion of a general factor implies, or as a profile of partially independent abilities? What does a fair comparison of human and artificial intelligence require, once the yardstick is defined? The next subsection address the dimensionality of the comparison; the subsequent one considers the differences in the resources available to humans and machines.

### *e. Unidimensional and multidimensional models of human intelligence and machine intelligence*

Another source of asymmetry has to do with the dimensionality of the comparison. In the psychology of human intelligence, a long tradition dating back to Spearman (1904) has explained the positive correlations between cognitive tests by a general factor, g, which hierarchical psychometric models, in turn, posit at the top of a hierarchy of broader abilities (Carroll, 1993). Neuroscience and neuropsychology have also contributed to the picture, suggesting that these abilities draw on partly dissociable mechanisms: Duncan and colleagues have linked g and fluid intelligence to a common frontoparietal “multiple-demand” pattern of brain activity (Duncan et al., 2000; Duncan, 2010). Fluid intelligence, however, seems to draw on this system but not on the language network (Woolgar et al., 2018), and the abilities underlying human formal linguistic competence differ from those underlying reasoning, world knowledge, and social cognition (Mahowald et al., 2024). Human intelligence is thus better described as a partly orthogonal profile of abilities from which a general factor can nonetheless be derived, rather than as a one-dimensional construct.

In a similar unidimensional fashion, machine intelligence is often gauged. Chollet (2019) has proposed defining intelligence as a system’s efficiency in learning new skills; the ARC-AGI benchmarks are based on this proposal. The analogy here is conceptual: ARC-AGI is not derived from a factor analysis of a test battery but rather summarizes a system’s performance on new problems in a single metric to rank both machines and humans, thus being in this sense conceptually close to Spearman’s monism. In March 2026, when ARC-AGI-3 debuted interactive environments, no frontier model scored higher than 1 percent while humans solved them all (ARC Prize Foundation, 2026). As of 10 November 2026, the official leaderboard reports scores of about 65-81 percent for the best models in the standard non-customized setting and above 97 percent when a provider-specific adapter is used (ARC Prize, 2026). In about eight months, then, the best models have gone from below 1 percent to about 65-81 percent. It is important to note, however, that this metric measures the number of actions required relative to a human baseline set at the second-best of ten first-time human players per environment; thus, scores approaching 100 percent only indicate performance close to the baseline, not performance above that of the average person.

A more differentiated picture emerges when comparing a range of abilities. CogGym (Wu et al., 2026) provides a standardized benchmark, drawn from 100 cognitive-science papers, covering 258 experiments on human commonsense reasoning, including theory of mind, causal and moral judgment, and physical reasoning. CogGym runs these experiments on 50 language and multimodal models under experimental settings matched to human participants. The best model-human agreement in terms of squared correlation between model predictions and the mean human responses is .59 for text experiments, .58 for image, and .43 for video; the corresponding split-half reliabilities for human data (Spearman–Brown corrected) are .93, .95, and .92. The models used were released between April 2024 and April 2026. This benchmark has shown slower progress than the near-saturated gains on formal benchmarks for math, coding, and STEM. Two of its features are particularly relevant to our discussion: it gauges the similarity of models to humans rather than their correctness, with many of its tasks lacking a single objective correct answer, thus indicating reduced human-likeness rather than reduced ability; the authors also checked whether low agreement could reflect superhuman competence (on the eleven tasks for which accuracy is reported, humans and Gemini 3.1 Pro do not differ significantly in accuracy, .79 and .73, respectively); finally, the human baseline is measured experimentally on the same tasks, and its reliability, rather than a perfect score, serves as the upper limit to model–human agreement – precisely what a psychologist would do.

A third strand of evidence also points in this direction, namely the fragmented nature of cognitive theory. Traditionally, cognitive psychology has employed domain-specific models, so that a model accounting for performance on one task (such as the n-back task) does not yield much insight into another (such as the Stroop effect or syllogistic reasoning). By fine-tuning Llama 3.1 70B on Psych-101 – a dataset covering trial-by-trial data from 160 experiments, 60,092 participants, and more than 10 million decisions – Binz et al. (2025) developed Centaur, which outperformed domain-specific cognitive models in predicting the decisions made by unseen participants in all but one of the tasks it was tested on (mean negative log-likelihood .44 vs .56; Cohen’s $d = .18$). Centaur also predicted behavior in modified cover stories, task structures, and a logical reasoning task (not included in training), and its internal representations became more similar to human neural activations after fine-tuning (although this was a minor effect in sentence-reading data). They have thus shown that a single model can capture a wide range of human behavior, without requiring a model for each dimension of behavior as traditional cognitive psychology’s micromodels did. However, the unity of the model is not the same as the unidimensionality of the construct it describes.

Two qualifications are in order here. The authors present Centaur as an intermediate step to a unified theory, not as one: the data it relies on are predominantly WEIRD, focused on learning and decision-making, and limited to experimental paradigms expressible in natural language. Moreover, a model can fit the data well without actually capturing human cognition: when tested outside the range of the original experiments, Centaur was reported to recall hundreds of digits in a digit-span task and to respond within a millisecond (Bowers et al., 2025); a critique from Zhejiang University notes that the fit may well reflect overfitting to statistical regularities in the prompts, rather than genuine understanding of instructions (Liu & Ding, 2025). No human subject recalls hundreds of digits. While the digit-span result is consistent with the hypothesis in section f (that models trained on human data may still have a much larger short-term memory than humans), it does not prove that this memory contributes to their reasoning performance, which is the crucial link of the hypothesis.

There is no contradiction between these results. What we expect, given the hypothesis that intelligence is a profile, not a one-dimensional construct, is that a benchmark that compresses novel problem-solving performance into a single metric can be approached, while a large battery of tasks reveals systematic deviations from humans. Neither result alone proves that artificial general intelligence has been reached, or that it is out of reach. What we see is that statements about whether machines have reached human-level intelligence are sensitive to the number of dimensions in the benchmark, to the human baseline, and to the date of the models tested. This is an empirical view, all whose premises can be verified and updated as new data emerge. CogGym also illustrates the principle of comparative symmetry we have proposed above: the human side of the benchmark is gauged with its own variance, not assumed to be at ceiling. It is therefore natural to extend it from commonsense reasoning to the capabilities discussed in the previous sections, in a multidimensional comparison in the style of CogGym.

### *f. The potential confound: “cognitive doping”*

The argument of comparative symmetry can go both ways. Just as we argue against idealizing human cognition, we should also be wary of attributing human-like capabilities to artificial systems that might be exploiting capacities humans do not have. In this spirit, and again with a touch of irony, we formulate the hypothesis of “cognitive doping”: some of the impressive capabilities of language models might be the result of having a short-term memory system with a much larger capacity than the human one.

This hypothesis is motivated by the fact that working memory capacity in humans correlates substantially with fluid intelligence, which is the broad ability in the psychometric models of intelligence, and the one most closely associated with the general factor g (Carroll, 1993). In the brains of neurotypical humans, working memory refers to the cognitive system involved in maintaining a small amount of information in an active, readily available state for a short time while the information is being processed and other actions are being executed, such as sentence comprehension or counterfactual reasoning (Engle, 2002). In humans, working memory capacity has been shown to have a strong association with fluid intelligence, the ability to reason based on novel information. In a reanalysis of 14 data sets, comprising over 3,100 young adults, Kane et al. (2005) report a median correlation of .72 between working memory capacity and fluid intelligence and reasoning factors. A meta-analysis of 86 samples, which estimated the true-score correlation between the two constructs, found it to be .479 (Ackerman et al., 2005). Whereas both groups agree that the constructs are not identical, they disagree about the degree of their association. Moreover, working memory is often studied directly (not as a proxy for intelligence) and is usually measured via the backward span task, in which the subject is asked to repeat a sequence in reverse order. In humans, the performance on these measures of working memory is limited to a few items, which is consistent with a capacity limit of about four chunks (Cowan, 2001). In humans, working memory capacity is positively associated with the performance on several cognitive tasks (e.g., fluid reasoning, reading, and math), although the strength of the association varies depending on the task and the measurement technique (Hartley & Hitch, 2022).

In contrast, current language models appear to operate in a completely different regime. One of us informally and non-exhaustively tested a few language models on the reverse-order word recall task and found that they could produce a list of 40 words from word 40 to word 1 with almost no errors. In contrast, a human participant would typically be able to recall only a few words in the correct reverse order. While this observation should not be taken as data, but rather as an informal observation, the fact that the task was performed at ceiling suggests the artificial short-term memory is much larger than the human one (we do not know by how much). Independently, Oh and Linzen (2026) have argued that mainstream language models are “superhuman” as models of human linguistic prediction, partly due to a much better memory of the previous words in the text, as well as a more powerful long-term memory of examples from the training data. They also noted that, as the language models became more accurate at predicting the next word, their fit to human reading data went down.

So, if working memory capacity is part of what enables g-like performance in humans, and the artificial short-term memory is much larger than the human one, then some of the impressive performance of language models on tasks involving holding and integrating a large amount of information might be due to this advantage, rather than the cognitive processes underlying this level of performance in humans.

Of course, this hypothesis has only indirect support and should be taken with caution. The limits of this hypothesis can be summarized as follows. First, the correlation between working memory and g-like capabilities in humans cannot be extrapolated far beyond the range of human abilities; the relationship could saturate or change form, and, in any case, the architectures involved are different. Second, the context window is not the same thing as working memory in the psychological sense. From the executive-attention perspective, working memory capacity refers to the active maintenance of information, which protects it from interference and enables attentional control (Engle, 2002); in the case of a transformer, the previous tokens are directly accessible. Thus, when we speak of the larger working memory in span tasks, we mean the larger short-term memory, not the larger working memory capacity. Third, in humans, the correlation between working memory and intelligence does not imply that a larger working memory is causally related to higher intelligence; indeed, the span training programs that improve working memory generally do not improve the measures of intelligence (Melby-Lervåg et al., 2016). Moreover, humans also have external memory aids, from shopping lists to notebooks, so the comparison is subject to what the comparison allows. This is analogous to the distinction between the results that are obtained for standard and harness-supported versions of ARC-AGI.

Furthermore, experimental studies of n-back training show that these associations do not translate into equally broad training effects: The training effect on n-back transfer to untrained n-back tasks is moderate, while the training effect on transfer to structurally dissimilar working-memory tasks is small and the effect on fluid reasoning and cognitive control tasks is very small on average. In sum, the n-back training can enhance performance in some untrained tasks, but the effect of task-specific learning is greater than the general cognitive enhancement effect (Soveri et al., 2017).

These considerations also suggest how to test this hypothesis. For example, one could compare the performance of humans and models on the reverse-order recall task, using the same items and list length, while restricting the model’s context window to what is humanly possible, and study whether the performance on g-like benchmarks (e.g., ARC-AGI) drops when the model’s short-term memory is reduced. In the spirit of the Corollary, this does not mean downgrading the artificial systems but rather using a symmetrical comparison. The symmetrical comparison requires being explicit about the differences in resources (such as short-term capacity) and, similarly, measuring, rather than assuming, the human cognition.

# Conclusion

Tesler’s Theorem highlights the instability of our judgments about AI: capacities once regarded as evidence of intelligence seem to lose some of their evidential force once AI systems acquire them. Yet this example also shows that such revisions need not to be unwarranted. They might be legitimate, if the benchmark becomes saturated, is susceptible to shortcuts, or does not actually capture the intended capacity. The problem is that in the light of the machine capabilities, the capacity is retrospectively reclassified as less valuable.

Our proposed Corollary identifies a complementary asymmetry that needs to be avoided. As the evidential bar for artificial intelligence rises, the human standard of comparison may become increasingly idealized. This is the idealization spiral described above: artificial systems may be required to display capacities that humans exhibit only partially, variably, and under limited conditions – such as robust generalization, statistical frequency independence, factual accuracy, or freedom from confabulation. The limitations of artificial systems are real, and shared behavioral limitations do not establish that humans and AI systems rely on the same underlying mechanisms. They do, however, call for symmetrical comparison: actual artificial systems should be assessed against actual human cognition.

The comparisons in the first subsections above show that the most frequently cited limitations of language models (next-word prediction, frequency dependence, hallucination, distraction from irrelevant information, difficulty with negation, overconfidence, phrasing sensitivity, and reasoning content effects) are all found in the human behavioral data (although, as we have seen, the human and the model studies do not use the same items and populations). But not all the similarities hold, for example, in arithmetic execution, and similar outcomes do not necessarily mean the same mechanisms. These limitations also have an expiration date. Many of them are becoming less severe with the improvement of the models, which means that for any generic claim about the difference from human cognition based on a given limitation, the models and the date must be stated.

The comparison also shows that the idea of an intelligence threshold – that the system passes or does not pass – is a bad conceptualization of intelligence. Rather, the comparison of human and artificial systems in multiple dimensions (generalization, sensitivity to experience and frequency, factual accuracy, calibration, self-monitoring, correction, autonomy) may reveal that the different systems do not match the human cognitive profile.

The criticisms discussed here are often based on an often-not-stated conceptualization of human intelligence, which is directly addressed by the evidence we discussed in the last two sections. The psychological literature distinguishes between the unidimensional and multidimensional models of human intelligence. The unidimensional model posits that human intelligence is primarily driven by a single general ability, which is common to all cognitive tests, and therefore the human intelligence can be captured by a single number. This model is associated with Spearman’s general factor g. In contrast, the multidimensional model, which is supported by the neuropsychological and neuroscientific research, holds that human intelligence is based on multiple, partially dissociable abilities. While a general factor can be extracted from them, it does not capture all human capabilities.

The best current artificial systems, when compared with ARC-AGI, a benchmark which is conceptually similar to the unidimensional model, now approach the human baseline defined by the authors. In contrast, the best models tested on CogGym, which is a benchmark that is in the spirit of the multidimensional model, where the benchmark is a large collection of experiments on commonsense reasoning, and the human reliability is the performance ceiling, still are clearly not human-like. Centaur, a single model fine-tuned on human behavioral data from 160 experiments, is better at predicting a held-out human participant than the domain-specific cognitive models. It shows that a single model can capture a general behavioral profile. It is not yet a theory, but it is a candidate for a domain-general model. Whether the model’s performance outside the experimental range is valid is disputed. Thus, whether AI has reached human-level intelligence, or not, depends on the construct that is measured, the number of dimensions that are sampled, and the human benchmark that is used.

The symmetrical comparison also means paying attention to the differences in resources, which are qualitatively different in humans and machines. The language models appear to have a much larger short-term memory than humans. Since in humans, the working memory capacity has a strong association with fluid intelligence, which is the broad ability in the psychometric models of intelligence, and the one most closely associated with the general factor g, part of the impressive capabilities of language models might be the result of this advantage.

We have presented the hypothesis of “cognitive doping” as a plausible hypothesis that has not been tested yet. It is only indirectly supported, and its limits have been clearly stated. In particular, the context window is not the same thing as the psychological working memory, and the correlation in the range of human abilities cannot be extrapolated beyond it. Similarly, the idea of agency should be treated as a multidimensional phenomenon, not as an all-or-nothing property. Goal-directedness, reason-responsiveness, self-monitoring, planning, and autonomy can be present or absent, and they can vary independently and to varying degrees. Thus, rather than asking whether an artificial system “really” possesses intelligence or agency, it may be more fruitful to ask which forms of intelligence or agency it exhibits, under what conditions, and to what degree.

Our Corollary aims to avoid idealizing the human side, while keeping the machine side empirical, without anthropomorphizing the machine, or downgrading the specificity of human cognition. When both sides are subject to the same evidential bar, the question is not simply whether artificial systems are on par with “human intelligence,” but rather, what cognitive and agential capacities they have, to what extent, and in which combinations. In short, the human benchmark should be measured, not imagined.

## Notes

[1] The dictum is attributed to Larry Tesler. Hofstadter (1979, p. 601) reports it as “AI is whatever hasn’t been done yet”; according to Tesler himself (n.d.), what he actually said was “Intelligence is whatever machines haven’t done yet.”

[2] McCorduck (2004) documents the recurrence of this pattern throughout the history of AI research.

[3] For an influential formulation of the objection, see Bender et al. (2021), who describe language models as “stochastic parrots.”

[4] See, for example, Vectara’s Hallucination Leaderboard for grounded summarization (Vectara, n.d.). The improvement is uneven across tasks: on more demanding closed-book benchmarks, hallucination rates remain high (Stanford HAI, 2026). For a broader review of how findings about LLMs age, see Queen and Zou (2026).

[5] For overviews, see Schacter (1999) and Loftus (2005).

## References

Ackerman, P. L., Beier, M. E., & Boyle, M. O. (2005). Working memory and intelligence: The same or different constructs? *Psychological Bulletin*, *131*(1), 30–60. doi: 10.1037/0033-2909.131.1.30.

Alon, N., Bloom, T. F., Gowers, W. T., Litt, D., Sawin, W., Shankar, A., Tsimerman, J., Wang, V., & Wood, M. M. (2026). *Remarks on the disproof of the unit distance conjecture*. Research manuscript accompanying the OpenAI result announced on May 20, 2026. https://cdn.openai.com/pdf/74c24085-19b0-4534-9c90-465b8e29ad73/unit-distance-remarks.pdf Also available as arXiv:2605.20695.

Alpöge, L. (2026, November 20). *Remark* [Four-page note]. https://alpo.ge/remark.pdf

Ambridge, B., Kidd, E., Rowland, C. F., & Theakston, A. L. (2015). The ubiquity of frequency effects in first language acquisition. *Journal of Child Language*, *42*(2), 239–273.

ARC Prize. (2026). *ARC-AGI-3 leaderboard*. Retrieved November 16, 2026, from https://arcprize.org/leaderboard

ARC Prize Foundation. (2026). *ARC-AGI-3: A new challenge for frontier agentic intelligence*. arXiv:2603.24621.

Attali, E., & Dalla Barba, G. (2013). Confabulation in healthy aging is related to poor encoding and retrieval of over-learned information. *Aging, Neuropsychology, and Cognition*, *20*(3), 339–355. doi: 10.1080/13825585.2012.711462.

Bartlett, F. C. (1932). *Remembering: A study in experimental and social psychology*. Cambridge University Press.

Bender, E. M., Gebru, T., McMillan-Major, A., & Shmitchell, S. (2021). On the dangers of stochastic parrots: Can language models be too big? *Proceedings of the 2021 ACM Conference on Fairness, Accountability, and Transparency*, 610–623.

Bender, E. M., & Koller, A. (2020). Climbing towards NLU: On meaning, form, and understanding in the age of data. *Proceedings of the 58th Annual Meeting of the Association for Computational Linguistics*, 5185–5198.

Binz, M., Akata, E., Bethge, M., Brändle, F., Callaway, F., Coda-Forno, J., … Schulz, E. (2025). A foundation model to predict and capture human cognition. *Nature*, *644*, 1002–1009. doi: 10.1038/s41586-025-09215-4.

Bowers, J. S., Puebla, G., Thorat, S., Tsetsos, K., & Ludwig, C. J. H. (2025). *Centaur: A model without a theory*. PsyArXiv. doi: 10.31234/osf.io/v9w37_v2.

Brewin, C. R., & Andrews, B. (2017). Creating memories for false autobiographical events in childhood: A systematic review. *Applied Cognitive Psychology*, *31*(1), 2–23. doi: 10.1002/acp.3220.

Buckner, C. (2013). Morgan’s Canon, meet Hume’s Dictum: Avoiding anthropofabulation in cross-species comparisons. *Biology & Philosophy*, *28*(5), 853–871. doi: 10.1007/s10539-013-9376-0.

Buckner, C. (2023). Black boxes or unflattering mirrors? Comparative bias in the science of machine behaviour. *The British Journal for the Philosophy of Science*, *74*(3), 681–712. doi: 10.1086/714960.

Cao, B., Cai, D., Zhang, Z., Zou, Y., & Lam, W. (2024). On the worst prompt performance of large language models. *Advances in Neural Information Processing Systems*, *37*.

Carpenter, A. C., & Schacter, D. L. (2017). Flexible retrieval: When true inferences produce false memories. *Journal of Experimental Psychology: Learning, Memory, and Cognition*, *43*(3), 335–349.

Carroll, J. B. (1993). *Human cognitive abilities: A survey of factor-analytic studies*. Cambridge University Press.

Chase, W. G, & Simon, H. A. (1973). *Perception in chess. Cognitive Psychology*, *4*(1), 55-81. https://doi.org/10.1016/0010-0285(73)90004-2.

Chollet, F. (2019). *On the measure of intelligence*. arXiv:1911.01547.

Coltheart, M. (2017). Confabulation and conversation. *Cortex*, *87*, 62–68. doi: 10.1016/j.cortex.2016.08.002.

Cowan, N. (2001). The magical number 4 in short-term memory: A reconsideration of mental storage capacity. *Behavioral and Brain Sciences*, *24*(1), 87–114.

Darley, E. J., Kent, C., & Kazanina, N. (2020). A “no” with a trace of “yes”: A mouse-tracking study of negative sentence processing. *Cognition*, *198*, 104084. doi: 10.1016/j.cognition.2019.104084.

Davis, E., & Marcus, G. (2025, July 22). DeepMind and OpenAI achieve IMO Gold. What does it all mean? *Marcus on AI*. https://garymarcus.substack.com/p/deepmind-and-openai-achieve-imo-gold

de Varda, A. G., D’Elia, F. P., Kean, H., Lampinen, A., & Fedorenko, E. (2025). The cost of thinking is similar between large reasoning models and humans. *Proceedings of the National Academy of Sciences*, *122*(47), e2520077122. https://doi.org/10.1073/pnas.2520077122.

Duncan, J. (2010). The multiple-demand (MD) system of the primate brain: Mental programs for intelligent behaviour. *Trends in Cognitive Sciences*, *14*(4), 172–179. doi: 10.1016/j.tics.2010.01.004.

Duncan, J., Seitz, R. J., Kolodny, J., Bor, D., Herzog, H., Ahmed, A., Newell, F. N., & Emslie, H. (2000). A neural basis for general intelligence. *Science*, *289*(5478), 457–460. doi: 10.1126/science.289.5478.457.

Ellis, N. C. (2002). Frequency effects in language processing: A review with implications for theories of implicit and explicit language acquisition. *Studies in Second Language Acquisition*, *24*(2), 143–188.

Engle, R. W. (2002). Working memory capacity as executive attention. *Current Directions in Psychological Science*, *11*(1), 19–23.

Firestone, C. (2020). Performance vs. competence in human–machine comparisons. *Proceedings of the National Academy of Sciences*, *117*(43), 26562–26571. doi: 10.1073/pnas.1905334117.

Frank, S. L., Otten, L. J., Galli, G., & Vigliocco, G. (2015). The ERP response to the amount of information conveyed by words in sentences. *Brain and Language*, *140*, 1–11. doi: 10.1016/j.bandl.2014.10.006.

García-Ferrero, I., Altuna, B., Álvez, J., Gonzalez-Dios, I., & Rigau, G. (2023). *This is not a dataset: A large negation benchmark to challenge large language models*. arXiv:2310.15941.

Gelly, S., Kocsis, L., Schoenauer, M., Sebag, M., Silver, D., Szepesvári, C., & Teytaud, O. (2012). The grand challenge of computer Go: Monte Carlo tree search and extensions. *Communications of the ACM*, *55*(3), 106–113.

Goldstein, A., Zada, Z., Buchnik, E., Schain, M., Price, A., Aubrey, B., Nastase, S. A., … Hasson, U. (2022). Shared computational principles for language processing in humans and deep language models. *Nature Neuroscience*, *25*(3), 369–380. doi: 10.1038/s41593-022-01026-4.

Hartley, T., & Hitch, G. J. (2022). Working memory. In F. C. Worrell (Ed.), *Oxford research encyclopedia of psychology*. Oxford University Press. doi: 10.1093/acrefore/9780190236557.013.768.

He, K., Zhang, X., Ren, S., & Sun, J. (2015). Delving deep into rectifiers: Surpassing human-level performance on ImageNet classification. *Proceedings of the IEEE International Conference on Computer Vision*, 1026–1034.

Hendrycks, D., Burns, C., Kadavath, S., Arora, A., Basart, S., Tang, E., Song, D., & Steinhardt, J. (2021). *Measuring mathematical problem solving with the MATH dataset*. NeurIPS 2021. arXiv:2103.03874.

Hendrycks, D., Zhao, K., Basart, S., Steinhardt, J., & Song, D. (2019). Natural adversarial examples. arXiv:1907.07174.

Hofstadter, D. R. (1979). *Gödel, Escher, Bach: An eternal golden braid*. Basic Books.

Johansson, P., Hall, L., Sikström, S., & Olsson, A. (2005). Failure to detect mismatches between intention and outcome in a simple decision task. *Science*, *310*(5745), 116–119.

Jones, C. R., & Bergen, B. K. (2024). People cannot distinguish GPT-4 from a human in a Turing test. arXiv:2405.08007.

Jones, C. R., & Bergen, B. K. (2025). Large language models pass the Turing test. arXiv:2503.23674.

Kane, M. J., Hambrick, D. Z., & Conway, A. R. A. (2005). Working memory capacity and fluid intelligence are strongly related constructs: Comment on Ackerman, Beier, and Boyle (2005). *Psychological Bulletin*, *131*(1), 66–71. doi: 10.1037/0033-2909.131.1.66.

Kieval, P. H. (2024). Artificial achievements. *Analysis*, *84*(1), 32–41. doi: 10.1093/analys/anad052.

Kocijan, V., Davis, E., Lukasiewicz, T., Marcus, G., & Morgenstern, L. (2023). The defeat of the Winograd Schema Challenge. *Artificial Intelligence*, *325*, 103971.

Kutas, M., & Federmeier, K. D. (2011). Thirty years and counting: Finding meaning in the N400 component of the event-related brain potential (ERP). *Annual Review of Psychology*, *62*, 621–647.

Kutas, M., & Hillyard, S. A. (1980). Reading senseless sentences: Brain potentials reflect semantic incongruity. *Science*, *207*(4427), 203–205.

Kutas, M., & Hillyard, S. A. (1984). Brain potentials during reading reflect word expectancy and semantic association. *Nature*, *307*(5947), 161–163.

Laban, P., Hayashi, H., Zhou, Y., & Neville, J. (2025). *LLMs get lost in multi-turn conversation*. arXiv:2505.06120.

Lampinen, A. K., Dasgupta, I., Chan, S. C. Y., Sheahan, H. R., Creswell, A., Kumaran, D., McClelland, J. L., & Hill, F. (2024). Language models, like humans, show content effects on reasoning tasks. *PNAS Nexus*, *3*(7), pgae233. doi: 10.1093/pnasnexus/pgae233.

Larionova, E. V., & Martynova, O. V. (2022). Frequency effects on spelling error recognition: An ERP study. *Frontiers in Psychology*, *13*, 834852. doi: 10.3389/fpsyg.2022.834852.

Lean and Mathlib communities. (2026, November 21). *Lean verification of the Riemann Hypothesis* [Blog post]. Lean community blog. https://leanprover-community.github.io/blog/posts/riemann-hypothesis/.

Lee, E. A. (2023). Deep neural networks, explanations, and rationality. In *Bridging the gap between AI and reality*, Lecture Notes in Computer Science, 14380, 11–21. Springer. https://doi.org/10.1007/978-3-031-46002-9_1.

Levesque, H. J. (2014). On our best behaviour. *Artificial Intelligence*, *212*, 27–35. https://doi.org/10.1016/j.artint.2014.03.007.

Levesque, H. J., Davis, E., & Morgenstern, L. (2012). The Winograd Schema Challenge. *Proceedings of the Thirteenth International Conference on Principles of Knowledge Representation and Reasoning*. AAAI Press.

Lewis, A. B., & Mayer, R. E. (1987). Students’ miscomprehension of relational statements in arithmetic word problems. *Journal of Educational Psychology*, *79*(4), 363–371.

Liu, W., & Ding, N. (2025). Can Centaur truly simulate human cognition? The fundamental limitation of instruction understanding. *National Science Open*, *5*(1), 20250053. doi: 10.1360/nso/20250053.

Loftus, E. F. (2005). Planting misinformation in the human mind: A 30-year investigation of the malleability of memory. *Learning & Memory*, *12*(4), 361–366.

Loftus, E. F., & Palmer, J. C. (1974). Reconstruction of automobile destruction: An example of the interaction between language and memory. *Journal of Verbal Learning and Verbal Behavior*, *13*(5), 585–589.

Luong, T., & Lockhart, E. (2025, July 21). *Advanced version of Gemini with Deep Think officially achieves gold-medal standard at the International Mathematical Olympiad*. Google DeepMind. https://deepmind.google/blog/advanced-version-of-gemini-with-deep-think-officially-achieves-gold-medal-standard-at-the-international-mathematical-olympiad/

Mahowald, K., Ivanova, A. A., Blank, I. A., Kanwisher, N., Tenenbaum, J. B., & Fedorenko, E. (2024). Dissociating language and thought in large language models. *Trends in Cognitive Sciences*, *28*(6), 517–540. doi: 10.1016/j.tics.2024.01.011.

McCorduck, P. (2004). *Machines who think: A personal inquiry into the history and prospects of artificial intelligence* (2nd ed.). A K Peters.

McCoy, R.T., Yao, S., Friedman, D., Hardy, M.D., & Griffiths, T.L. (2024). Embers of autoregression show how large language models are shaped by the problem they are trained to solve, *PNAS*, Oct. 4, *121*(41), https://pmc.ncbi.nlm.nih.gov/articles/PMC11474099/.

Melby-Lervåg, M., Redick, T. S., & Hulme, C. (2016). Working memory training does not improve performance on measures of intelligence or other measures of “far transfer”: Evidence from a meta-analytic review. *Perspectives on Psychological Science*, *11*(4), 512–534.

Michaelov, J. A., Bardolph, M. D., Van Petten, C. K., Bergen, B. K., & Coulson, S. (2024). Strong prediction: Language model surprisal explains multiple N400 effects. *Neurobiology of Language*, *5*(1), 107–135. doi: 10.1162/nol_a_00105.

Michaelov, J. A., & Bergen, B. K. (2020). *How well does surprisal explain N400 amplitude under different experimental conditions?* arXiv:2010.04844.

Millière, R., & Rathkopf, C. (2024). Anthropocentric bias and the possibility of artificial cognition. arXiv:2407.03859.

Mitchell, M. (2026, June 8). Jagged intelligence: The dangerous unknowns at the heart of LLMs. *The Yale Review*. https://yalereview.org/article/melanie-mitchell-jagged-intelligence

Moore, D. A., & Healy, P. J. (2008). The trouble with overconfidence. *Psychological Review*, *115*(2), 502–517. doi: 10.1037/0033-295X.115.2.502.

Moore, D. A., & Schatz, D. (2017). The three faces of overconfidence. *Social and Personality Psychology Compass*, *11*(8), e12331. doi: 10.1111/spc3.12331.

Nangia, N., & Bowman, S. R. (2019). Human vs. Muppet: A conservative estimate of human performance on the GLUE benchmark. *Proceedings of the 57th Annual Meeting of the Association for Computational Linguistics*, 4566–4575.

Newell, A., Shaw, J. C., & Simon, H. A. (1958). Chess-playing programs and the problem of complexity. *IBM Journal of Research and Development*, *2*(4), 320–335.

Ng, J. J. H., Lee, K., & Khng, K. H. (2017). Irrelevant information in math problems need not be inhibited: Students might just need to spot them. *Learning and Individual Differences*, 60, 46-55. doi: 10.1016/j.lindif.2017.09.008.

Nisbett, R. E., & Wilson, T. D. (1977). Telling more than we can know: Verbal reports on mental processes. *Psychological Review*, *84*(3), 231–259.

Nordmeyer, A. E., & Frank, M. C. (2023). Pragmatic felicity facilitates the production and comprehension of negation. *Collabra: Psychology*, *9*(1), 67931. doi: 10.1525/collabra.67931.

Oh, B.-D., & Linzen, T. (2026). To model human linguistic prediction, make LLMs less superhuman. *Trends in Cognitive Sciences*. Advance online publication. doi: 10.1016/j.tics.2026.05.008.

Opedal, A., Stolfo, A., Shirakami, H., Jiao, Y., Cotterell, R., Schölkopf, B., Saparov, A., & Sachan, M. (2024). Do language models exhibit the same cognitive biases in problem solving as human learners? *Proceedings of the 41st International Conference on Machine Learning*, *235*, 38762–38778.

OpenAI. (2026, August 1). *Ten advances in mathematics and theoretical computer science*. Research announcement and accompanying technical report. https://openai.com/index/ten-advances-in-mathematics/.

Oremus, W. (2022). Google’s AI passed a famous test – and showed how the test is broken. *The Washington Post*, 17 June 2022. https://www.washingtonpost.com/technology/2022/06/17/google-ai-lamda-turing-test/.

Parra, M., Hoff, E., & Core, C. (2011). Relations among language exposure, phonological memory, and language development in Spanish–English bilingually developing 2-year-olds. *Journal of Experimental Child Psychology*, *108*(1), 113–125.

Pezdek, K., & Lam, S. (2007). What research paradigms have cognitive psychologists used to study “false memory,” and what are the implications of these choices? *Consciousness and Cognition*, *16*(1), 2–17.

Queen, O., & Zou, J. (2026, November 2). *The shelf life of LLM findings* [Interactive preprint]. Stanford University. https://zou-group.github.io/llm-claims-shelf-life/

Rabovsky, M., Hansen, S. S., & McClelland, J. L. (2018). Modelling the N400 brain potential as change in a probabilistic representation of meaning. *Nature Human Behaviour*, *2*, 693–705. doi: 10.1038/s41562-018-0406-4.

Recht, B., Roelofs, R., Schmidt, L., & Shankar, V. (2019). Do ImageNet classifiers generalize to ImageNet? *Proceedings of the 36th International Conference on Machine Learning*, 5389–5400.

Roediger, H. L., & McDermott, K. B. (1995). Creating false memories: Remembering words not presented in lists. *Journal of Experimental Psychology: Learning, Memory, and Cognition*, *21*(4), 803–814.

Russakovsky, O., Deng, J., Su, H., Krause, J., Satheesh, S., Ma, S., Huang, Z., Karpathy, A., Khosla, A., Bernstein, M., Berg, A. C., & Fei-Fei, L. (2015). ImageNet Large Scale Visual Recognition Challenge. *International Journal of Computer Vision*, *115*(3), 211–252.

Salant, Y., Spenkuch, J. L., & Almof, D. (2025), The memory premium (NBER Working Paper No. 33649). *National Bureau of Economic Research*. https://doi.org/10.3386/w33649.

Salaudeen, O., Reuel, A., Wang, A., & Koyejo, S. (2025, September). *Validating claims about AI: A policymaker’s guide*. Stanford Institute for Human-Centered Artificial Intelligence, Policy Brief. https://hai.stanford.edu/assets/files/hai-policy-brief-validating-claims-about-ai.pdf.

Santoro, E., & Monin, B. (2023). The AI Effect: People rate distinctively human attributes as more essential to being human after learning about artificial intelligence advances. *Journal of Experimental Social Psychology*, *107*, 104464.

Schacter, D. L. (1999). The seven sins of memory: Insights from psychology and cognitive neuroscience. *American Psychologist*, *54*(3), 182–203.

Schrimpf, M., Blank, I. A., Tuckute, G., Kauf, C., Hosseini, E. A., Kanwisher, N., Tenenbaum, J. B., & Fedorenko, E. (2021). The neural architecture of language: Integrative modeling converges on predictive processing. *Proceedings of the National Academy of Sciences*, *118*(45), e2105646118.

Seth, A. K. (2026, January 14). The mythology of conscious AI. *Noema Magazine*. https://www.noemamag.com/the-mythology-of-conscious-ai/

Shi, F., Chen, X., Misra, K., Scales, N., Dohan, D., Chi, E., Schärli, N., & Zhou, D. (2023). Large language models can be easily distracted by irrelevant context. *Proceedings of the 40th International Conference on Machine Learning*, 31210–31227.

Simon, H. A., & Newell, A. (1958). Heuristic problem solving: The next advance in operations research. *Operations Research*, *6*(1), 1–10. doi: 10.1287/opre.6.1.1.

Singh, A., Lamichhane, B., Devkota, S., Dhakal, U., & Dhakal, C. (2024). Do large language models show human-like biases? Exploring confidence–competence gap in AI. *Information*, *15*(2), 92. doi: 10.3390/info15020092.

Soveri, A., Antfolk, J., Karlsson, L., Salo, B., & Laine, M. (2017). Working memory training revisited: A multi-level meta-analysis of n-back training studies. *Psychonomic Bulletin & Review*, *24*(4), 1077–1096. doi: 10.3758/s13423-016-1217-0.

Spearman, C. (1904). General intelligence, objectively determined and measured. *American Journal of Psychology*, *15*(2), 201–293.

Stanford HAI. (2026). *Artificial Intelligence Index Report 2026*. Stanford University.

Supasiraprapa, S. (2019). Frequency effects on first and second language compositional phrase comprehension and production. *Applied Psycholinguistics*, *40*(4), 987–1017.

Szewczyk, J. M., & Federmeier, K. D. (2022). Context-based facilitation of semantic access follows both logarithmic and linear functions of stimulus probability. *Journal of Memory and Language*, *123*, 104311. doi: 10.1016/j.jml.2021.104311.

Tesler, L. (n.d.). Adages and coinages. https://nomodes.com/larry-tesler-consulting/adages-and-coinages

Tian, Y., & Breheny, R. (2016). Dynamic pragmatic view of negation processing. In *Negation and polarity: Experimental perspectives* (pp. 21–43). Springer. doi: 10.1007/978-3-319-17464-8_2.

Trinh, T. H., Wu, Y., Le, Q. V., He, H., & Luong, T. (2024). Solving olympiad geometry without human demonstrations. *Nature*, *625*(7995), 476–482. doi: 10.1038/s41586-023-06747-5.

Truong, T. H., Baldwin, T., Verspoor, K., & Cohn, T. (2023). *Language models are not naysayers: An analysis of language models on negation benchmarks*. arXiv:2306.08189.

Tversky, A., & Kahneman, D. (1981). The framing of decisions and the psychology of choice. *Science*, *211*(4481), 453–458. doi: 10.1126/science.7455683.

Van Petten, C., & Kutas, M. (1990). Interactions between sentence context and word frequency in event-related brain potentials. *Memory & Cognition*, *18*(4), 380–393. doi: 10.3758/BF03197127.

Van Petten, C., & Kutas, M. (1991). Influences of semantic and syntactic context on open- and closed-class words. *Memory & Cognition*, *19*(1), 95–112. doi: 10.3758/BF03198500.

Varshney, N., Raj, S., Mishra, V., Chatterjee, A., Sarkar, R., Saeidi, A., & Baral, C. (2024). *Investigating and addressing hallucinations of LLMs in tasks involving negation*. arXiv:2406.05494.

Vectara. (n.d.). Hallucination leaderboard. https://github.com/vectara/hallucination-leaderboard

Walters, W. H., & Wilder, E. I. (2023). Fabrication and errors in the bibliographic citations generated by ChatGPT. *Scientific Reports*, *13*, 14045.

Wang, A., Pruksachatkun, Y., Nangia, N., Singh, A., Michael, J., Hill, F., Levy, O., & Bowman, S. R. (2019). SuperGLUE: A stickier benchmark for general-purpose language understanding systems. *Advances in Neural Information Processing Systems*, *32*, 3266–3280.

Wang, A., Singh, A., Michael, J., Hill, F., Levy, O., & Bowman, S. R. (2018). GLUE: A multi-task benchmark and analysis platform for natural language understanding. *Proceedings of the 2018 EMNLP Workshop BlackboxNLP: Analyzing and Interpreting Neural Networks for NLP*, 353–355.

Wang, A. Y., Fuchs, L. S., & Fuchs, D. (2016). Cognitive and linguistic predictors of mathematical word problems with and without irrelevant information. *Learning and Individual Differences*, *52*, 79–87.

Weber, B. (1996, February 19). Mean chess-playing computer tears at meaning of thought. *The New York Times*.

Woolgar, A., Duncan, J., Manes, F., & Fedorenko, E. (2018). Fluid intelligence is supported by the multiple-demand system not the language system. *Nature Human Behaviour*, *2*(3), 200–204.

Wu, J., Wang, Y. S., Aarya, S., Schulze Buschoff, L. M., Collins, K. M., de Varda, A., …, Tenenbaum, J. B. (2026). CogGym: Towards large-scale comparative evaluation of human and machine cognition. arXiv:2609.21259.

Wu, Z., Qiu, L., Ross, A., Akyürek, E., Chen, B., Wang, B., Kim, N., Andreas, J., & Kim, Y. (2024). “Reasoning or Reciting? Exploring the Capabilities and Limitations of Language Models Through Counterfactual Tasks”, NAACL, 1819-1862.

Xiong, M., Hu, Z., Lu, X., Li, Y., Fu, J., He, J., & Hooi, B. (2023). *Can LLMs express their uncertainty? An empirical evaluation of confidence elicitation in LLMs*. arXiv:2306.13063.

Zhou, Y., Zhu, Y., Antognini, D., Kim, Y., & Zhang, Y. (2024). *Paraphrase and solve: Exploring and exploiting the impact of surface form on mathematical reasoning in large language models*. arXiv:2404.11500.

Zhu, B., Chen, C., Loftus, E. F., Lin, C., He, Q., Chen, C., Li, H., Xue, G., Lu, Z., & Dong, Q. (2010). Individual differences in false memory from misinformation: Cognitive factors. *Memory*, *18*(5), 543–555.